\PassOptionsToPackage{table}{xcolor}

\documentclass[10pt,twocolumn,letterpaper]{article}

\usepackage[pagenumbers]{cvpr}

\usepackage[table]{xcolor}
\usepackage{multirow}

\definecolor{cvprblue}{rgb}{0.21,0.49,0.74}
\usepackage[pagebackref,breaklinks,colorlinks,allcolors=cvprblue]{hyperref}

\def\confName{CVPR}
\def\confYear{2027}

\title{Score Frames, Select Tokens: Question-Weighted Cross-Frame Token Coverage for Video Large Language Models}

\author{Zhiqian Yang \quad Bowen Wang\thanks{Corresponding author.} \quad Junhao Chen \quad Yupei Guo \quad Fumio Okura \quad Yuta Nakashima\\
The University of Osaka, Japan\\
{\tt\small \{zhiqian, wang, n-yuta\}@im.sanken.osaka-u.ac.jp}}

\begin{document}
\maketitle
\begin{abstract}
Training-free visual token compression enables efficient video understanding with large language models (LLMs) by reducing the number of visual tokens processed by the LLM. Existing question-aware methods typically operate at either the token level, scoring and selecting individual tokens, or the frame level, allocating token budgets or selecting entire frames based on frame-level relevance. In this work, we show that frames are better suited for relevance scoring, while tokens are better suited for selection. Contrastive vision-language encoders, such as CLIP and SigLIP, primarily align text with global image representations rather than individual patch representations. Consequently, we find that question-token similarity often fails to identify relevant tokens, resulting in worse performance than question-agnostic selection. While frame-level scoring provides more reliable relevance estimates, selecting entire frames is too coarse to preserve the information needed to answer a question. Motivated by these observations, we propose FraCT (Frame-Relevance-guided Coverage of Tokens), which weights a cross-frame facility location objective by question-frame similarity to select representative tokens and merges unselected tokens into them to preserve additional information. Experiments with LLaVA-OneVision, LLaVA-Video, and Qwen3-VL demonstrate that FraCT achieves state-of-the-art accuracy among training-free, pre-LLM visual token compression methods across token budgets ranging from 10\% down to 1\%.
\end{abstract}

\begin{figure}[t]
  \centering
  \includegraphics[width=\linewidth]{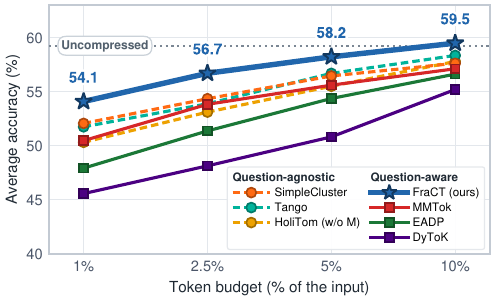}
  \caption{Accuracy against the token budget on LLaVA-OneVision (average over four benchmarks; numbers: FraCT). FraCT achieves state-of-the-art accuracy among training-free pre-LLM compressors across all evaluated token budgets. The other compared methods are in \cref{tab:main}.}
  \label{fig:teaser}
\end{figure}

\section{Introduction}
\label{sec:intro}

Video large language models (LLMs) \cite{li2024llavaov,zhang2024llavavideo,bai2025qwen3vl} process videos as thousands of visual tokens, incurring substantial computational costs. Training-free visual token compression reduces these costs without retraining LLMs, and it need not rely on the LLM's internal information. Existing works either preserve general video content through question-agnostic token merging, clustering, or selection \cite{visionzip2025,shen2025fastvid,holitom2025,floc2025,tango2026,unicomp2026,simplecluster2026}, or prioritize question-relevant information through question-aware compression \cite{mmtok2026,zhang2025cdpruner,echoprune2026,eadp2026,tang2025aks,liu2025bolt,dytok2025}. Intuitively, the latter should perform better under tight token budgets, where retaining only information relevant to the question becomes increasingly important. \emph{Contrary to this expectation, our evaluation on LLaVA-OneVision in \cref{fig:teaser} shows that existing question-aware compressors operating before the LLM generally underperform question-agnostic methods at evaluated token budgets of 10\% or lower}.

Existing question-aware compressors differ in how they score visual information and select tokens. Some estimate question relevance at the token level and select tokens either globally across the video \cite{mmtok2026,echoprune2026} or independently within each frame \cite{zhang2025cdpruner,eadp2026}. Others estimate relevance at the frame level and retain entire frames \cite{tang2025aks,liu2025bolt} or allocate token budgets to individual frames or segments \cite{dytok2025,adatp2025,metok2025,kvtp2025}. Despite these differences, existing methods tend to couple relevance scoring with selection at the same granularity: token-level scoring directly guides token selection, while frame-level scoring determines which frames to retain or how many tokens to keep from each. This raises a fundamental question: \emph{Is the granularity best suited for relevance scoring also the best suited for token selection?}

We empirically show that relevance scoring and token selection favor different granularities. \emph{Frame-level scoring is more reliable}. Contrastive vision-language encoders such as CLIP \cite{radford2021clip} and SigLIP \cite{zhai2023siglip} primarily align text with whole images rather than individual patches, making text-patch similarity unreliable or even misleading \cite{maskclip2022,clipsurgery2023,clearclip2024,litelvlm2026}. Consistent with this, we find that question-token similarity often ranks question-relevant tokens below irrelevant ones, whereas question-frame similarity tends to prioritize frames containing relevant objects (\cref{sec:revisit}). Using question-token similarity for pre-LLM compression can therefore perform worse than question-agnostic selection (\cref{sec:where-read}). \emph{Token-level selection is more effective}. Selecting entire frames retains question-irrelevant regions at the expense of relevant tokens in other frames. Given the same frame scores and token budget, frame-level selection consistently underperforms global token-level selection across all evaluated budgets (\cref{sec:how-spend}).

Building on these findings, we propose FraCT (\textbf{\underline{Fra}}me-Relevance-guided \textbf{\underline{C}}overage of \textbf{\underline{T}}okens), a training-free visual token compressor that scores frames but selects tokens globally across the video. FraCT estimates frame relevance using question-frame similarity from a contrastive encoder, then uses these scores to weight a coverage-based token selection objective adapted from the question-agnostic FLoC \cite{floc2025}. This allows FraCT to select tokens that collectively represent the video while prioritizing information relevant to the question. Unselected tokens are subsequently merged into their most similar selected tokens, with the same relevance scores guiding the merging process.

Extensive experiments on LLaVA-OneVision, LLaVA-Video, and Qwen3-VL demonstrate that FraCT achieves state-of-the-art accuracy among training-free pre-LLM compressors across all evaluated token budgets, from 10\% down to 1\% (\cref{fig:teaser}, \cref{tab:main}, and \cref{fig:budget}). Notably, on LLaVA-OneVision, FraCT matches the accuracy of the uncompressed model at just 10\% of the visual tokens, with computational cost comparable to that of question-agnostic compression (\cref{tab:efficiency}), and is about as accurate as the best compared method given twice the token budget.

Our key contribution is to establish that \emph{relevance scoring and token selection require different granularities for effective question-aware visual token compression}. We reveal that question-token similarity can systematically misidentify relevant visual information, whereas frame-level relevance scoring combined with global token-level selection offers a more reliable and effective alternative. FraCT validates this principle across multiple video LLMs and tight token budgets, demonstrating that question-aware compression can outperform question-agnostic methods without substantially increasing computational cost.

\section{Related Work}
\label{sec:related}

\noindent\textbf{Video LLMs.}
Video LLMs~\cite{li2024llavaov,zhang2024llavavideo,llavanextvideo2024,bai2025qwen3vl} typically encode each sampled frame into hundreds of visual tokens, resulting in thousands of tokens per video and substantial LLM prefill costs. Some approaches incorporate token compression into the model architecture and require dedicated training~\cite{moviechat2024,llamavid2024,chatunivi2024,longvu2025}. In contrast, training-free compression reduces visual tokens at inference time without modifying or retraining the underlying model~\cite{fastv2024,visionzip2025,dycoke2025,shen2025fastvid}.

\noindent\textbf{Question-agnostic compression.}
Question-agnostic compressors select visual tokens without considering the input question. Existing approaches retain tokens receiving high attention from the vision encoder~\cite{visionzip2025}, merge or prune redundant tokens across frames~\cite{dycoke2025,prunevid2025,holitom2025,sttm2025,shen2025fastvid}, or favor distinctive or diverse tokens~\cite{vidcom2_2025,unicomp2026,kitoke2026,tango2026}. Another approach is coverage-based selection, exemplified by FLoC~\cite{floc2025} and SimpleCluster~\cite{simplecluster2026}, which aim to preserve the video's overall visual content. Building on FLoC's coverage-based selection, FraCT weights cross-frame token coverage by question-based frame relevance to prioritize information relevant to answering the question.

\noindent\textbf{Question-aware compression.}
Some methods use attention from intermediate LLM layers to score visual tokens~\cite{fastv2024,flexselect2025} or combine it with question-token similarity to guide coverage-based selection~\cite{qcpruner2026}. Others first compress visual tokens before the LLM and further prune them using internal attention~\cite{dycoke2025,prunevid2025,holitom2025,flashvid2026}. However, attention-based scoring requires processing the tokens through the LLM layers from which attention is obtained, limiting computational savings.
Methods operating before the LLM typically estimate question relevance at either the token or frame level. Token-level methods compute relevance using LLM input embeddings~\cite{mmtok2026,echoprune2026}, first-layer attention~\cite{coverpruner2026}, or contrastive vision-language encoders~\cite{zhang2025cdpruner,eadp2026}, and use these scores to guide selection based on coverage, diversity, or redundancy. Frame-level methods estimate relevance using image-text models~\cite{tang2025aks,liu2025bolt,kvtp2025,adatp2025,metok2025} or smaller vision-language models~\cite{dytok2025,quota2025}, and either retain entire frames~\cite{tang2025aks,liu2025bolt,logicinframes2025} or allocate token budgets to individual frames or segments~\cite{dytok2025,quota2025,adatp2025,metok2025,kvtp2025}. In contrast, FraCT uses frame-level relevance scores to guide global token selection across the video, without allocating separate token budgets to individual frames.

\section{Revisiting Question-Token Similarity}
\label{sec:revisit}

\begin{figure*}[t]
  \centering
  \includegraphics[width=\textwidth,trim=0 6 0 0,clip]{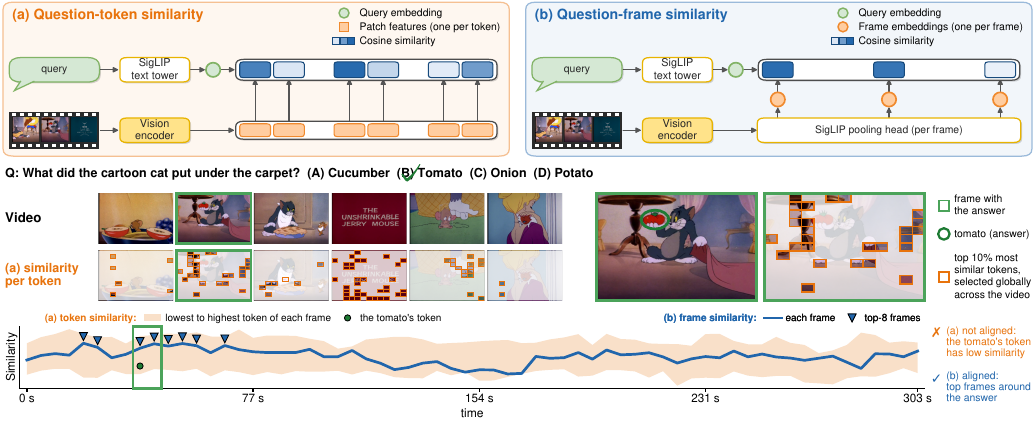}
  \caption{Question-token versus question-frame similarity on a video using LLaVA-Video. \textbf{Top:} (a) Question-token similarity compares the query embedding with individual patch features, while (b) question-frame similarity uses pooled frame embeddings. \textbf{Middle:} Sampled video frames with the top 10\% most question-similar tokens, selected globally across the video, highlighted (orange boxes). These tokens largely miss the tomato (green circle), the object needed to answer the question. \textbf{Bottom:} Question-token similarity ranges within each frame (orange shading) and question-frame similarity over time (blue line). The tomato token scores low, whereas frames containing the answer receive high scores. Similarities are standardized separately over the video.}
  \label{fig:finding}
\end{figure*}

\subsection{Preliminaries}
\label{sec:revisit-pre}

A video LLM encodes each frame into patch features, which are then projected into visual tokens for the LLM. Existing question-aware compressors that score tokens by similarity before the LLM estimate token relevance as cosine similarity between the question and individual tokens in one of two feature spaces: the patch feature space of a contrastive vision-language encoder~\cite{zhang2025cdpruner,eadp2026} (\cref{fig:finding}a) or the LLM's input embedding space~\cite{mmtok2026,echoprune2026}. The resulting scores are used to select or weight visual tokens.

However, contrastive encoders such as CLIP~\cite{radford2021clip} and SigLIP~\cite{zhai2023siglip} are trained to align text with whole images through pooled image embeddings (\cref{fig:finding}b), rather than with individual patches. As a result, text-patch similarity does not necessarily reflect patch-level relevance. Such similarity can be noisy or even inverted, scoring background regions above the objects named in the text~\cite{maskclip2022,clipsurgery2023,clearclip2024,litelvlm2026}.

\subsection{Question-Token Misalignment}
\label{sec:revisit-mis}

\begin{table}[t]
\centering
\caption{AUROC of question-token and question-frame similarity on LLaVA-OneVision (Sec.~\ref{sec:revisit-mis}): (a) tokens of the target objects, (b) tokens of the frames in the annotated interval, each against all other tokens of the video. Planted sign: a yellow sign with a word, pasted onto one frame of each of 214 Video-MME videos; the question asks for the word. An AUROC of 0.5 is chance.}
\label{tab:vidstg}
\small
\setlength{\tabcolsep}{3pt}
\resizebox{\columnwidth}{!}{\begin{tabular}{lccccccc}
\toprule
 & \multicolumn{6}{c}{VidSTG} &  \\
\cmidrule(lr){2-7}
Similarity from & All & People & Objects & Small & Medium & Large & \smash[t]{\shortstack{Planted\\sign}} \\
\midrule
\rowcolor{gray!15}\multicolumn{8}{l}{\emph{(a) Tokens}} \\
SigLIP patches~\cite{zhang2025cdpruner,eadp2026} & 0.44 & 0.43 & 0.46 & 0.43 & 0.44 & 0.46 & 0.32 \\
LLM input embeddings~\cite{mmtok2026,echoprune2026} & 0.42 & 0.43 & 0.41 & 0.42 & 0.43 & 0.42 & 0.26 \\
\midrule
LLM attention, layer 19~\cite{flexselect2025} & 0.61 & 0.62 & 0.61 & 0.70 & 0.60 & 0.54 & 0.99 \\
\midrule
\rowcolor{gray!15}\multicolumn{8}{l}{\emph{(b) Frames}} \\
SigLIP patches & 0.49 & 0.49 & 0.49 & 0.49 & 0.49 & 0.49 & 0.48 \\
LLM input embeddings & 0.50 & 0.50 & 0.49 & 0.49 & 0.50 & 0.50 & 0.50 \\
\midrule
LLM attention, layer 19 & 0.51 & 0.52 & 0.51 & 0.52 & 0.52 & 0.51 & 0.77 \\
\midrule
\textbf{Image embedding (FraCT)} & 0.65 & 0.66 & 0.63 & 0.66 & 0.64 & 0.65 & 0.96 \\
\bottomrule
\end{tabular}}

\end{table}

To examine whether the misalignment of text-patch similarity also occurs in video question answering, we use VidSTG~\cite{zhang2020vidstg}, which provides questions about objects in videos (\eg, ``What walks in front of a man in white?'') along with their bounding boxes and annotated temporal intervals. Using all 5,693 test questions, we compute question-token and question-frame similarities on LLaVA-OneVision. For token-level evaluation, we regard tokens whose patches overlap the annotated objects by more than 50\% as relevant. We rank all tokens across each video by their similarity scores and evaluate the rankings using AUROC, which measures the probability that a relevant token ranks above an irrelevant one. An AUROC of 0.5 indicates chance-level ranking, while values below 0.5 indicate that relevant tokens tend to rank lower. \Cref{tab:vidstg} reports the mean AUROC across questions. For comparison, we also evaluate question-to-token attention from layer 19 of the LLM~\cite{flexselect2025}. We also construct a controlled setting by inserting a sign containing a word into one frame of each of 214 Video-MME videos and forming a question that explicitly asks for the word.

Both question-token similarity measures yield mean AUROCs below 0.5 (\cref{tab:vidstg}a). Specifically, AUROC falls below 0.5 for 67\% of questions using SigLIP patch features and 78\% using LLM input embeddings. Thus, question-relevant tokens tend to rank below irrelevant ones, regardless of whether the target objects are people or other objects, or whether their bounding boxes are small or large. This inversion is even more pronounced in the planted-sign setting, where the question explicitly identifies the target. In contrast, attention from LLM layer 19 ranks relevant tokens above chance level in both settings. The results suggest that the relevant information is present in the visual tokens, but question-token similarity fails to identify it reliably (\cref{fig:finding}).

Question-frame similarity, in contrast, provides more reliable relevance estimates (\cref{tab:vidstg}b). To evaluate this, we treat tokens from frames within the annotated temporal interval as positive and rank all tokens across the video, assigning each frame's score to all its tokens for frame-level similarity. While question-token similarity performs near chance level, question-frame similarity based on pooled image embeddings consistently ranks relevant frames higher, including the frame containing the planted sign. \Cref{fig:finding} illustrates this difference: token-level similarity highlights regions scattered across the video, largely missing the answer, whereas frame-level similarity peaks around the frames containing it. This finding is consistent with the training objective of contrastive encoders, which align text with whole-image embeddings rather than individual patches (\cref{sec:revisit-pre}). It motivates our use of frame-level relevance in FraCT.

\section{Method}
\label{sec:method}

\begin{figure*}[t]
  \centering
  \includegraphics[width=\textwidth,trim=0 11 0 11,clip]{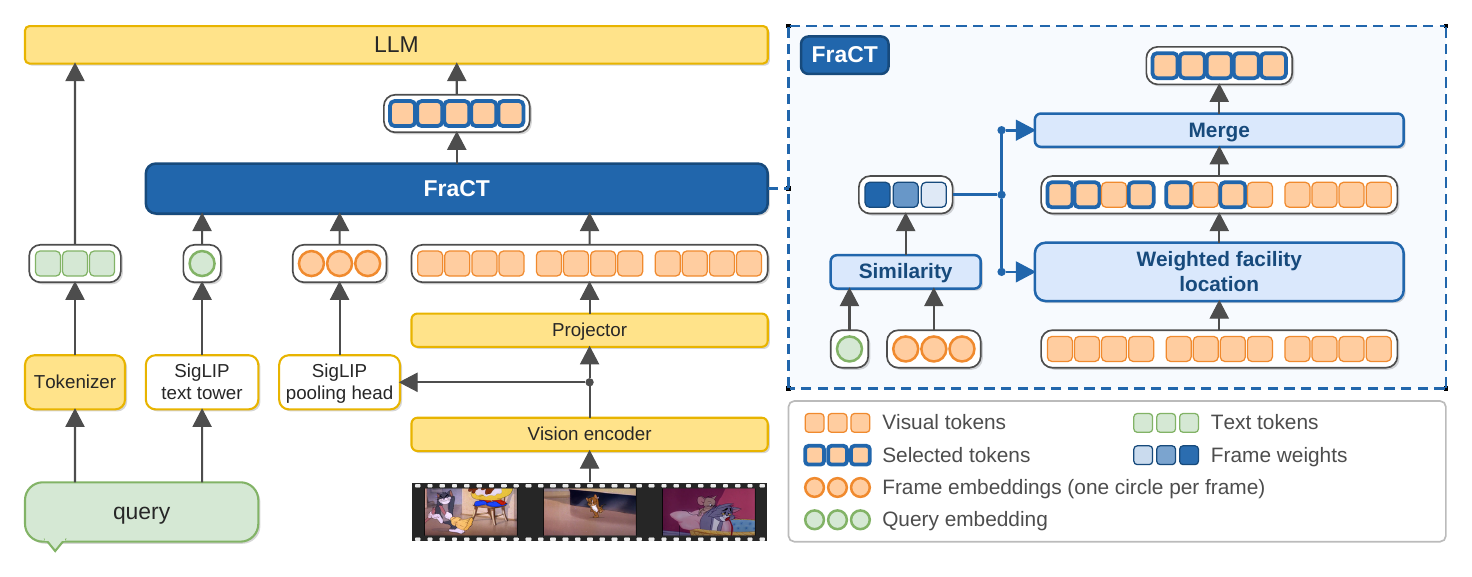}
  \caption{Overview of FraCT on LLaVA-Video. SigLIP's text tower and pooling head produce query and frame embeddings, respectively. Their cosine similarities are converted into frame relevance weights (\cref{sec:read}), which guide facility location to select $K$ tokens globally across the video, prioritizing question-relevant information (\cref{sec:spend}). Finally, unselected tokens are merged into their most similar selected tokens using the same weights (\cref{sec:merge}).}
  \label{fig:method}
\end{figure*}

FraCT is a training-free compressor that operates entirely before the LLM (\cref{fig:method}). It scores frames by their relevance to the question (\cref{sec:read}) and uses the scores to weight a facility location objective for token selection (\cref{sec:spend}). Unselected tokens are merged into their most similar selected tokens using the same weights (\cref{sec:merge}).

\subsection{Problem Formulation}
\label{sec:setting}

Given an input video, a video LLM samples $T$ frames, indexed by $t = 1,\dots,T$, each encoded into $P$ visual tokens, yielding $N = T \times P$ tokens $\{h_i\}_{i=1}^{N}$, and then transformed to $\{x_i\}_{i=1}^{N}$ for the LLM by a projector. Let $t(i) \in \{1,\ldots,T\}$ denote the frame containing token $x_i$. Given a query consisting of a question $q$ and answer options $\{o_m\}_{m=1}^{M}$, and a token budget $K \ll N$, our goal is to compress the $N$ visual tokens into $K$ tokens while preserving the information needed to answer the question.

\subsection{Scoring Frames}
\label{sec:read}

FraCT estimates each frame's relevance to the question using its image embedding, the representation aligned with text during contrastive training (\cref{sec:revisit}). SigLIP~\cite{zhai2023siglip} obtains this embedding through a pooling head, which video LLMs using SigLIP typically discard when extracting visual features. FraCT restores SigLIP's final layer normalization and pooling head $H$ to obtain the image embedding $g_t = H(h_t)$ from the vision features $h_t$ of frame $t$. SigLIP's text encoder $E$ provides the corresponding text embeddings.

FraCT combines the question with each answer option $o_m$ and takes the maximum image-text similarity across the resulting texts. It also subtracts the similarity to a generic null query, $\varnothing = \text{``\textit{a frame of a video}''}$, to suppress question-independent similarity. The relevance score of frame $t$ is thus computed using cosine similarity $\cos(\cdot, \cdot)$ as
\begin{equation}
r_t = \max_{m} [\cos(g_t, E(q \oplus o_m)) - \cos(g_t, E(\varnothing))],
\label{eq:relevance}
\end{equation}
where $\oplus$ denotes text concatenation.

FraCT converts the score into non-negative weights for facility location (Sec.~\ref{sec:spend}) by standardizing them across frames and applying an exponential transformation:
\begin{equation}
w_t = \exp\left(\frac{r_t - \mu}{\sigma}\right),
\label{eq:weight}
\end{equation}
where $\mu$ and $\sigma$ denote the mean and standard deviation of $\{r_t\}_{t=1}^{T}$. Standardization accounts for variations in the distribution of relevance scores across videos and questions, making each frame's weight depend on its relative relevance within the video.

For Qwen3-VL, which encodes pairs of consecutive frames into shared token sequences, FraCT assigns each pair the average relevance of its two frames, computed with a separate SigLIP (\cref{sec:setup}).

\subsection{Selecting Tokens}
\label{sec:spend}

FraCT selects $K$ tokens globally from all $N$ visual tokens, without allocating separate budgets to individual frames. Following FLoC~\cite{floc2025}, it uses facility location to select representative tokens that collectively cover the video's visual information. Unlike FLoC, however, FraCT weights each token by the relevance of its frame, prioritizing coverage of question-relevant content. Let $\mathcal{S}_K$ denote the set of $K$ token indices. This yields the weighted facility location objective
\begin{equation}
F(\mathcal{S}_K) = \sum_{i=1}^{N} w_{t(i)}
\max_{j \in \mathcal{S}_K} \cos(x_i, x_j),
\label{eq:fl}
\end{equation}
where the inner maximum measures how well token $i$ is represented by its most similar selected token $j$. The same assignment is later used for token merging. Since exact optimization is computationally expensive, FraCT follows FLoC in greedily selecting the token with the largest marginal gain in $F(\mathcal{S}_k)$ for $k = 1,\dots,K$ until the budget $K$ is reached. Lazy evaluation~\cite{minoux1978accelerated} reduces the computational cost without changing the greedy selection. We denote this sub-optimal set with $K$ tokens as $\mathcal{S}^\star$.

\subsection{Merging}
\label{sec:merge}

To preserve information not fully captured by the selected tokens, FraCT merges the remaining $N-K$ tokens into them, following recent question-agnostic compressors~\cite{shen2025fastvid,kitoke2026}. Each unselected token is assigned to its most similar selected token $j \in \mathcal{S}^\star$, forming a group $\mathcal{C}_j$ of indices of tokens similar to $j$ that also includes $j$ itself. The merged token $\hat{x}_j$ is computed as the frame-relevance-weighted average of the group:
\begin{equation}
\hat{x}_j = \frac{\sum_{i \in \mathcal{C}_j} w_{t(i)} x_i}{\sum_{i \in \mathcal{C}_j} w_{t(i)}}.
\label{eq:merge}
\end{equation}
The weighting gives greater influence to tokens from question-relevant frames.

Since a group $\mathcal{C}_j$ may contain tokens representing content that persists across multiple frames, the selected token $j$ does not necessarily indicate when that content first appears. To better preserve temporal information, FraCT places each merged token at the earliest frame of the temporally contiguous group containing $j$, following the principle of temporal merging~\cite{sttm2025,holitom2025}. Specifically, it traces backward from frame $t(j)$ as long as each preceding frame contains a token from $\mathcal{C}_j$. In the earliest frame reached, $\hat{x}_j$ replaces the token in $\mathcal{C}_j$ most similar to $x_j$. The merged tokens are then ordered by their assigned positions. For backbones with explicit positional information, they inherit the corresponding positions, including the row layout of LLaVA-Video and the 3D rotary positions and timestamps of Qwen3-VL. For Qwen3-VL, DeepStack features are also merged using the same groups and weights.

\section{Experiments}
\label{sec:experiments}

\begin{table*}[t!]
\centering
\caption{Comparison with state-of-the-art methods on LLaVA-OneVision-7B at 10, 5, 2.5 and 1\% of the input. Token counts are per video. Avg.: mean of the four benchmarks (per benchmark at 5\% and 2.5\% in supplementary Sec.~\ref{sec:supp-ov}). Bold: best, excluding FlexSelect and the italic cells. $^\flat$Whole frames, set in italics since they exceed the budget: 4 (12.5\%) in the 10\% columns, 2 (6.3\%) at 5\%, 1 (3.1\%) at 2.5 and 1\%; at 5, 2.5 and 1\% BOLT's sampler returns a single frame. Methods controlled by a retention ratio roughly meet the budget  (supplementary Sec.~\ref{sec:supp-repro}). $^\dagger$Re-implemented from the paper. $^\S$Applied to all tokens of the video.}
\label{tab:main}
\small
\setlength{\tabcolsep}{5.3pt}
\begin{tabular}{lcccccccccccc}
\toprule
 & \multicolumn{5}{c}{10\% (627 tokens)} & 5\% & 2.5\% & \multicolumn{5}{c}{1\% (63 tokens)} \\
\cmidrule(lr){2-6}\cmidrule(lr){7-7}\cmidrule(lr){8-8}\cmidrule(lr){9-13}
Method & MVB & LVB & MLVU & VMME & Avg. & Avg. & Avg. & MVB & LVB & MLVU & VMME & Avg. \\
\midrule
Uncompressed (6,272 tokens) & 58.7 & 56.1 & 63.2 & 59.0 & 59.2 & 59.2 & 59.2 & 58.7 & 56.1 & 63.2 & 59.0 & 59.2 \\
\midrule \rowcolor{gray!15}\multicolumn{13}{l}{\emph{Question-agnostic}} \\
\hspace{4mm}SimpleCluster~\cite{simplecluster2026} & 56.5 & 55.1 & 62.2 & 56.6 & 57.6 & 56.5 & 54.3 & 51.3 & 48.6 & 57.1 & 51.3 & 52.1 \\
\hspace{4mm}Tango~\cite{tango2026} & 57.3 & 56.1 & 62.7 & 57.3 & 58.3 & 56.7 & 53.9 & 52.1 & 48.5 & 55.4 & 51.0 & 51.7 \\
\hspace{4mm}HoliTom (w/o M)~\cite{holitom2025} & \textbf{57.5} & 55.3 & 61.3 & 57.0 & 57.8 & 55.5 & 53.1 & 50.5 & 46.7 & 55.4 & 48.6 & 50.3 \\
\hspace{4mm}UniComp~\cite{unicomp2026} & 56.0 & 55.6 & 62.0 & 56.7 & 57.6 & 55.9 & 53.0 & 48.7 & 46.7 & 53.3 & 46.6 & 48.8 \\
\hspace{4mm}FLoC~\cite{floc2025}$^\dagger$ & 57.0 & 54.6 & 62.7 & 57.3 & 57.9 & 56.2 & 54.0 & 50.1 & 47.9 & 54.9 & 50.5 & 50.8 \\
\hspace{4mm}FastVID~\cite{shen2025fastvid} & 56.6 & 54.7 & 60.5 & 56.8 & 57.2 & 55.2 & 52.0 & 44.4 & 43.2 & 51.6 & 46.2 & 46.4 \\
\hspace{4mm}VisionZip~\cite{visionzip2025} & 53.4 & 49.4 & 60.4 & 53.2 & 54.1 & 49.0 & 46.7 & 41.5 & 43.0 & 52.7 & 44.1 & 45.3 \\
\midrule \rowcolor{gray!15}\multicolumn{13}{l}{\emph{Score tokens before the LLM, select tokens}} \\
\hspace{4mm}MMTok~\cite{mmtok2026}$^\S$ & 56.8 & 54.1 & 61.2 & 56.4 & 57.1 & 55.6 & 53.8 & 50.0 & 47.2 & 54.7 & 50.0 & 50.5 \\
\hspace{4mm}EchoPrune~\cite{echoprune2026} & 55.1 & 52.2 & 60.6 & 54.7 & 55.7 & 52.4 & 50.1 & 46.0 & 44.7 & 52.3 & 45.7 & 47.2 \\
\midrule \rowcolor{gray!15}\multicolumn{13}{l}{\emph{Score tokens before the LLM, select per frame}} \\
\hspace{4mm}CDPruner~\cite{zhang2025cdpruner} & 53.1 & 52.5 & 60.4 & 54.1 & 55.0 & 51.9 & 50.3 & 44.9 & 45.0 & 54.0 & 48.4 & 48.1 \\
\hspace{4mm}EADP~\cite{eadp2026} & 55.4 & 54.7 & 60.1 & 56.2 & 56.6 & 54.4 & 51.4 & 46.4 & 45.5 & 53.2 & 46.6 & 47.9 \\
\midrule \rowcolor{gray!15}\multicolumn{13}{l}{\emph{Score frames before the LLM, select per frame}} \\
\hspace{4mm}DyToK~\cite{dytok2025} & 54.8 & 50.6 & 59.9 & 55.5 & 55.2 & 50.8 & 48.1 & 41.6 & 43.1 & 52.3 & 45.3 & 45.6 \\
\hspace{4mm}AKS~\cite{tang2025aks}$^\flat$ & \textit{55.0} & \textit{53.9} & \textit{61.2} & \textit{54.7} & \textit{56.2} & \textit{53.6} & \textit{51.4} & \textit{50.1} & \textit{50.6} & \textit{56.0} & \textit{48.8} & \textit{51.4} \\
\hspace{4mm}BOLT~\cite{liu2025bolt}$^\flat$ & \textit{53.4} & \textit{53.5} & \textit{59.9} & \textit{52.8} & \textit{54.9} & \textit{49.8} & \textit{46.7} & \textit{49.1} & \textit{44.1} & \textit{50.4} & \textit{43.4} & \textit{46.7} \\
\midrule \rowcolor{gray!15}\multicolumn{13}{l}{\emph{Score tokens inside the LLM}} \\
\hspace{4mm}FlashVID~\cite{flashvid2026} & 56.6 & 55.1 & 63.4 & 58.0 & 58.3 & 55.7 & 52.7 & 43.6 & 44.4 & 52.7 & 46.9 & 46.9 \\
\midrule \rowcolor{gray!15}\multicolumn{13}{l}{\emph{Higher cost: score all tokens at layer 19 of the LLM}} \\
\rowcolor{gray!15}\hspace{4mm}\color{gray}FlexSelect~\cite{flexselect2025} & \color{gray}57.7 & \color{gray}57.2 & \color{gray}64.9 & \color{gray}60.2 & \color{gray}60.0 & \color{gray}59.3 & \color{gray}57.8 & \color{gray}53.6 & \color{gray}52.8 & \color{gray}61.8 & \color{gray}55.4 & \color{gray}55.9 \\
\midrule \rowcolor{gray!15}\multicolumn{13}{l}{\emph{Score frames before the LLM, select tokens}} \\
\hspace{4mm}FraCT (ours) & 56.8 & \textbf{58.6} & \textbf{64.4} & \textbf{58.1} & \textbf{59.5} & \textbf{58.2} & \textbf{56.7} & \textbf{52.4} & \textbf{51.5} & \textbf{59.1} & \textbf{53.3} & \textbf{54.1} \\
\bottomrule
\end{tabular}
\end{table*}

\subsection{Setup}
\label{sec:setup}

\noindent\textbf{Benchmarks.}
We evaluate FraCT on four benchmarks commonly used by the compared methods: MVBench~\cite{li2024mvbench}, LongVideoBench~\cite{wu2024longvideobench}, MLVU~\cite{zhou2025mlvu}, and
Video-MME~\cite{fu2025videomme} (without subtitles). Following the protocol in FastVID~\cite{shen2025fastvid}, we report the official evaluation metric for each benchmark and the average across the four.

\noindent\textbf{Implementation details.}
We apply FraCT to LLaVA-OneVision-7B~\cite{li2024llavaov} (32 frames, $32\times196$ visual tokens), LLaVA-Video-7B~\cite{zhang2024llavavideo} (64 frames, $64\times169$) and Qwen3-VL-8B~\cite{bai2025qwen3vl} (up to 128 frames, up to 16,384 tokens), with frames sampled as in LMMs-Eval~\cite{zhang2024lmmseval}. The budget is 10, 5, 2.5 or 1\% of the visual tokens. FraCT uses the same settings on every backbone, benchmark and budget. On the two LLaVA backbones, whose vision towers keep SigLIP's weights nearly unchanged, it applies SigLIP's pooling head and text tower to the backbone's own features. Qwen3-VL's encoder starts from SigLIP2~\cite{tschannen2025siglip2} but is trained further with the LLM, and the pooling head no longer turns its features into reliable frame embeddings (supplementary Sec.~\ref{sec:supp-q3}); on Qwen3-VL, FraCT therefore scores frames with a separate SigLIP. Differences between methods are given with 95\% intervals from 10,000 bootstrap resamples over videos.

\noindent\textbf{Compared methods.}
We compare FraCT with the published training-free compressors grouped in \cref{tab:main}, with FlexSelect~\cite{flexselect2025} as a higher-cost reference; all methods use the same inputs, and their settings are given in supplementary Sec.~\ref{sec:supp-repro}.

\subsection{Main Results}
\label{sec:main}

\noindent\textbf{Comparison with the state of the art.}
\Cref{tab:main} compares FraCT with the published compressors on LLaVA-OneVision; FlexSelect, which runs LLM layers on all tokens, is shown for reference. At 10\%, FraCT reaches 59.5, above the best compared method (Tango and FlashVID, 58.3) and the uncompressed input (59.2). It is the most accurate on LongVideoBench, MLVU and Video-MME, and 0.7 points below the best on MVBench (HoliTom). At lower budgets its lead is larger: 1.5, 2.4 and 2.0 points over the best compared method at 5\%, 2.5\% and 1\%; at 1\% it keeps 91\% of the uncompressed accuracy.

\noindent\textbf{Question-aware compressors.}
Existing question-aware compressors operating before the LLM generally underperform question-agnostic methods. At a 10\% token budget, the six best-performing pre-LLM methods are all question-agnostic, and every pre-LLM question-aware method performs worse than at least six of the seven question-agnostic methods. This trend persists at lower budgets, where only MMTok achieves accuracy comparable to some question-agnostic methods. FlashVID, which additionally performs question-guided pruning inside the LLM, matches the best question-agnostic method at 10\% but falls behind most of them at lower budgets. FlexSelect is the only method that outperforms FraCT, by 0.5--1.8 points, but requires processing all visual tokens through 19 LLM layers, incurring three to four times the computational cost (\cref{sec:cost}).

\subsection{Other Backbones}
\label{sec:backbones}

\begin{figure*}[t!]
  \centering
  \includegraphics[width=\textwidth]{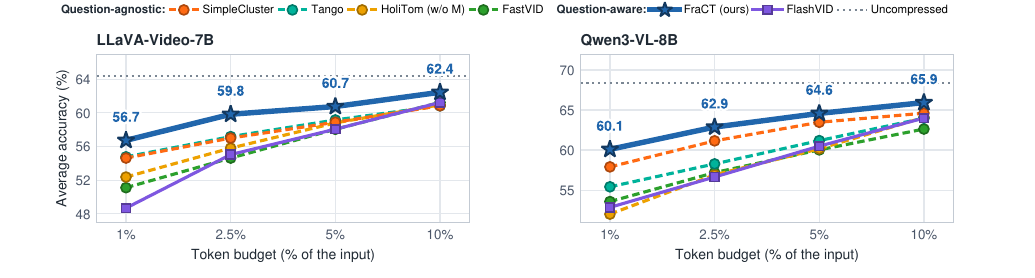}
  \vspace{-7mm}
  \caption{Token budget versus accuracy on LLaVA-Video and Qwen3-VL (averages over four benchmarks).}
  \label{fig:budget}
\end{figure*}

We further evaluate FraCT on LLaVA-Video and Qwen3-VL (\cref{fig:budget}); detailed results are in
supplementary Sec.~\ref{sec:supp-backbones}.
FraCT is the most accurate at every budget on both backbones.
On LLaVA-Video it gains 1.2 points from the best compared method at 10\% (FastVID and FlashVID) and 1.5 to 2.6 points
at lower budgets.
On Qwen3-VL, FraCT increases 1.1 to 2.2 points compared to SimpleCluster, the
strongest among all compared methods at every budget.

\subsection{Cost}
\label{sec:cost}

\begin{table}[t]
\centering
\caption{Efficiency comparison on LLaVA-OneVision-7B at 1 and 10\% of the input. +GB: extra weights.
Latency is measured on Video-MME with one RTX A6000. $^\flat$Whole frames, as in \cref{tab:main}, set in italics since they exceed the budget.}
\label{tab:efficiency}
\small
\setlength{\tabcolsep}{2.2pt}
\begin{tabular}{lccccccc}
\toprule
 & & \multicolumn{2}{c}{TFLOPs} & \multicolumn{2}{c}{Latency (s)} & \multicolumn{2}{c}{Accuracy} \\
\cmidrule(lr){3-4}\cmidrule(lr){5-6}\cmidrule(lr){7-8}
Method & +GB & 1\% & 10\% & 1\% & 10\% & 1\% & 10\% \\
\midrule
Uncompressed & 0.00 & 121.1 & 121.1 & 1.59 & 1.59 & 59.2 & 59.2 \\
\midrule \rowcolor{gray!15}\multicolumn{8}{l}{\emph{Question-agnostic}} \\
\hspace{4mm}SimpleCluster & 0.00 & 23.8 & 31.9 & 0.72 & 0.90 & 52.1 & 57.6 \\
\hspace{4mm}Tango & 0.03 & 24.0 & 31.8 & 0.77 & 0.85 & 51.7 & 58.3 \\
\hspace{4mm}HoliTom (w/o M) & 0.00 & 24.0 & 31.7 & 0.74 & 0.83 & 50.3 & 57.8 \\
\hspace{4mm}UniComp & 0.03 & 24.2 & 31.6 & 0.87 & 0.94 & 48.8 & 57.6 \\
\hspace{4mm}FLoC & 0.00 & 24.0 & 31.6 & 0.74 & 0.99 & 50.8 & 57.9 \\
\hspace{4mm}FastVID & 0.03 & 23.8 & 31.4 & 0.71 & 0.79 & 46.4 & 57.2 \\
\hspace{4mm}VisionZip & 0.00 & 23.9 & 31.4 & 0.73 & 0.80 & 45.3 & 54.1 \\
\midrule \rowcolor{gray!15}\multicolumn{8}{l}{\emph{Score tokens before the LLM, select tokens}} \\
\hspace{4mm}MMTok & 0.00 & 24.0 & 31.6 & 0.75 & 0.93 & 50.5 & 57.1 \\
\hspace{4mm}EchoPrune & 0.00 & 23.7 & 31.3 & 0.71 & 0.79 & 47.2 & 55.7 \\
\midrule \rowcolor{gray!15}\multicolumn{8}{l}{\emph{Score tokens before the LLM, select per frame}} \\
\hspace{4mm}CDPruner & 0.84 & 23.8 & 31.3 & 0.72 & 0.87 & 48.1 & 55.0 \\
\hspace{4mm}EADP & 0.84 & 23.8 & 31.3 & 0.72 & 0.80 & 47.9 & 56.6 \\
\midrule \rowcolor{gray!15}\multicolumn{8}{l}{\emph{Score frames before the LLM, select per frame}} \\
\hspace{4mm}DyToK & 1.66 & 54.2 & 61.7 & 1.48 & 1.50 & 45.6 & 55.2 \\
\hspace{4mm}AKS$^\flat$ & 0.83 & 17.9 & 27.8 & 0.39 & 0.51 & \textit{51.4} & \textit{56.2} \\
\hspace{4mm}BOLT$^\flat$ & 0.80 & 17.0 & 27.0 & 0.43 & 0.55 & \textit{46.7} & \textit{54.9} \\
\midrule \rowcolor{gray!15}\multicolumn{8}{l}{\emph{Score tokens inside the LLM}} \\
\hspace{4mm}FlashVID & 0.00 & 24.1 & 31.9 & 0.72 & 0.84 & 46.9 & 58.3 \\
\midrule \rowcolor{gray!15}\multicolumn{8}{l}{\emph{Higher cost: score all tokens at layer 19 of the LLM}} \\
\hspace{4mm}\color{gray}FlexSelect & \color{gray}0.00 & \color{gray}91.4 & \color{gray}99.0 & \color{gray}1.32 & \color{gray}1.40 & \color{gray}55.9 & \color{gray}60.0 \\
\midrule \rowcolor{gray!15}\multicolumn{8}{l}{\emph{Score frames before the LLM, select tokens}} \\
\hspace{4mm}FraCT (ours) & 0.87 & 24.4 & 32.0 & 0.78 & 1.04 & 54.1 & 59.5 \\
\bottomrule
\end{tabular}
\end{table}

\Cref{tab:efficiency} compares the cost per question on LLaVA-OneVision at 1\% and 10\% budgets; FLOPs include the vision
encoder, relevance scoring, token selection, and the LLM prefill (details in supplementary Sec.~\ref{sec:supp-cost}).
Like the question-agnostic compressors, FraCT reduces the computation to about one fifth of the uncompressed forward pass at
1\% and a quarter at 10\%, and it is within 0.6 TFLOPs of every one of them at both budgets.
Its only extra weights are SigLIP's pooling head and text tower, since the image embedding of each frame comes from the
backbone's own vision tower.
DyToK, which runs a smaller video LLM over the whole input, and FlexSelect, which runs 19 layers of the backbone's LLM
on all tokens, need about twice and three to four times the computation of FraCT.
AKS and BOLT pass only the frames they keep through the backbone and cost less, but are less accurate than FraCT: AKS by
2.7 and 3.3 points at 1 and 10\%, BOLT by 4.6 points at 10\%.

\section{Ablation Studies and Analysis}
\label{sec:analysis}

We validate FraCT's central design principle, \ie, that relevance scoring and token selection benefit from different granularities, and examine the contributions of its individual components. Unless otherwise noted, experiments use LLaVA-OneVision, and accuracy is averaged across the four benchmarks.

\subsection{Frame-Level Relevance Scoring}
\label{sec:where-read}

\begin{table}[t]
\caption{Scoring frames or tokens against the question, on LLaVA-OneVision and on LLaVA-NeXT-Video, whose vision encoder is CLIP. For each
backbone, first row: accuracy without the question; other rows: change relative to it. $^\ast$Significant at the 95\%
level.}
\label{tab:reading}
\centering
\small
\setlength{\tabcolsep}{2pt}
\resizebox{\columnwidth}{!}{\begin{tabular}{lcccc}
\toprule
Scores from & 10\% & 5\% & 2.5\% & 1\% \\
\midrule
\rowcolor{gray!15}\multicolumn{5}{l}{\emph{LLaVA-OneVision (SigLIP)}} \\
No question & 58.2 & 56.7 & 55.1 & 52.2 \\
\midrule
SigLIP patches, per token & $-$1.6$^\ast$ & $-$1.4$^\ast$ & $-$1.2$^\ast$ & $-$1.2$^\ast$ \\
LLM embeddings, per token & $-$1.4$^\ast$ & $-$1.8$^\ast$ & $-$1.9$^\ast$ & $-$1.8$^\ast$ \\
SigLIP patches, frame mean & $-$1.8$^\ast$ & $-$1.7$^\ast$ & $-$2.4$^\ast$ & $-$1.8$^\ast$ \\
LLM embeddings, frame mean & $-$1.8$^\ast$ & $-$2.0$^\ast$ & $-$2.1$^\ast$ & $-$1.7$^\ast$ \\
\midrule
\textbf{Image embedding, per frame (FraCT)} & +1.3$^\ast$ & +1.6$^\ast$ & +1.6$^\ast$ & +1.9$^\ast$ \\
\midrule
\rowcolor{gray!15}\multicolumn{5}{l}{\emph{LLaVA-NeXT-Video (CLIP)}} \\
No question & 44.4 & 43.4 & 42.0 & 40.2 \\
\midrule
\textbf{Image embedding, per frame (FraCT)} & +0.4 & +1.4$^\ast$ & +1.3$^\ast$ & +1.0$^\ast$ \\
\bottomrule
\end{tabular}}

\end{table}

\noindent\textbf{Frame-level versus token-level scoring.}
\Cref{tab:reading} compares different relevance scoring methods while keeping token selection and merging fixed. Scoring individual tokens using either SigLIP patch features or LLM input embeddings reduces accuracy by 1.2--1.9 points compared with question-agnostic selection across all budgets. Averaging these scores within each frame performs even worse, with drops of 1.7--2.4 points. In contrast, scoring frames using pooled image embeddings improves accuracy by 1.3--1.9 points. These results show that the benefit comes not simply from scoring at the frame level, but from using image embeddings explicitly aligned with text during contrastive training (\cref{sec:revisit}).

\noindent\textbf{Generalization to other compressors and encoders.}\\*
Frame-level relevance scoring also benefits other token selection methods. Incorporating FraCT's frame weights into SimpleCluster and a KiToke-style density sampler~\cite{kitoke2026} improves accuracy by up to 1.9 and 2.0 points, respectively, with larger gains at lower budgets (supplementary Sec.~\ref{sec:supp-plugin}). The benefit is not limited to SigLIP: on LLaVA-NeXT-Video~\cite{llavanextvideo2024}, whose vision encoder is CLIP~\cite{radford2021clip}, frame-level scoring improves accuracy over question-agnostic selection by 1.0--1.4 points at 1--5\% budgets, with a smaller gain of 0.4 points at 10\% (\cref{tab:reading}).

\subsection{Global Token-Level Selection}
\label{sec:how-spend}

\begin{table}[t]
\caption{Whole frames against one token pool with FraCT's frame relevance, at the same number of selected tokens, on
LLaVA-OneVision. + merging: every other token joins its most similar selected token (Sec.~\ref{sec:merge}).}
\label{tab:wholeframe}
\centering
\small
\setlength{\tabcolsep}{3.5pt}
\begin{tabular}{lccc}
\toprule
Selected tokens (frames' worth) & 196 (1) & 392 (2) & 784 (4) \\
\midrule
(a) whole frames & 52.7 & 54.4 & 55.9 \\
(b) whole frames + merging & 54.8 & 56.2 & 57.2 \\
(c) token pool & 56.3 & 58.0 & 59.1 \\
(d) \textbf{token pool + merging (FraCT)} & 56.7 & 58.3 & 59.4 \\
\midrule
(c) $-$ (a) & +3.6 & +3.5 & +3.2 \\
(d) $-$ (b) & +1.9 & +2.1 & +2.1 \\
\bottomrule
\end{tabular}

\end{table}

\noindent\textbf{Token-level versus frame-level selection.}
\Cref{tab:wholeframe} compares global token selection with whole-frame selection using the same relevance scores and token budgets, equivalent to one, two, or four frames. Selecting tokens globally across the video improves accuracy by 3.2--3.6 points over retaining the most relevant whole frames. Even when unselected tokens are merged in both cases, global token selection maintains an advantage of approximately 2 points. These results confirm that frame-level scoring is more effective when combined with fine-grained token selection.

\noindent\textbf{Per-frame budget allocation.}
We also test allocating the budget to frames by their relevance and then selecting tokens within each frame. This approach performs closer to FraCT but remains up to 1.0 point less accurate, most at 1\% (\cref{tab:ablation}). Thus, allowing tokens from all frames to compete for a shared budget is more effective than imposing per-frame quotas.

\subsection{Component Contributions and Design Choices}
\label{sec:ablation}

\begin{table}[t]
\centering
\caption{Ablation study on LLaVA-OneVision (average of the four benchmarks). Each variant changes one choice of FraCT.}
\label{tab:ablation}
\small
\setlength{\tabcolsep}{2pt}
\begin{tabular}{lcccccc}
\toprule
 & Merging & Frame relevance & 10\% & 5\% & 2.5\% & 1\% \\
\midrule
FLoC~\cite{floc2025} & $\times$ & $\times$ & 57.9 & 56.2 & 54.0 & 50.8 \\
 & $\checkmark$ & $\times$ & 58.2 & 56.7 & 55.1 & 52.2 \\
\textbf{FraCT (ours)} & $\checkmark$ & $\checkmark$ & 59.5 & 58.2 & 56.7 & 54.1 \\
\midrule
\rowcolor{gray!15}\multicolumn{7}{l}{\emph{Variants of FraCT}} \\
\multicolumn{3}{l}{\quad question stem only} & 58.4 & 57.8 & 55.9 & 53.3 \\
\multicolumn{3}{l}{\quad mean over the options} & 59.2 & 58.1 & 56.3 & 54.0 \\
\multicolumn{3}{l}{\quad without the null query} & 59.4 & 58.3 & 56.5 & 54.5 \\
\multicolumn{3}{l}{\quad separate SigLIP model} & 59.1 & 58.4 & 56.6 & 54.3 \\
\multicolumn{3}{l}{\quad uniform merging} & 59.3 & 58.4 & 56.6 & 53.4 \\
\multicolumn{3}{l}{\quad at the selected token} & 59.2 & 57.8 & 56.6 & 54.0 \\
\multicolumn{3}{l}{\quad share of budget} & 59.0 & 58.2 & 56.4 & 53.1 \\
\bottomrule
\end{tabular}

\end{table}

\Cref{tab:ablation} evaluates the contributions of frame relevance weighting and token merging, starting from the question-agnostic FLoC~\cite{floc2025}. Adding token merging improves accuracy by 0.3--1.4 points, particularly at lower budgets. Incorporating question-based frame weights further improves accuracy by 1.3--1.9 points, yielding an overall gain of 1.6--3.3 points over FLoC. These results confirm that both components contribute to FraCT's performance.

Including answer options when computing frame relevance improves accuracy by 0.4--1.1 points compared with using the question alone. In contrast, averaging similarities across options instead of taking their maximum reduces accuracy by only 0.1--0.4 points, while removing the null query changes accuracy by $-0.2$ to $+0.4$ points. Neither difference is statistically significant. Varying how sharply these scores are turned into frame weights is analyzed in supplementary Sec.~\ref{sec:supp-beta}.

Using a separate SigLIP encoder instead of reusing the backbone's visual features changes accuracy by only $-0.4$ to $+0.2$ points. Thus, FraCT can avoid an additional image encoder when the backbone retains SigLIP's pretrained representations, as in both LLaVA models.  For token merging, replacing frame relevance weights with uniform weights reduces accuracy by 0.7 points at 1\%, but makes little difference at higher budgets (within 0.2 points). Finally, placing merged tokens at the estimated onset of their visual content rather than at the selected tokens' original positions improves accuracy by up to 0.4 points overall and by 0.5--1.0 points on MVBench, where temporal information is particularly important (supplementary Sec.~\ref{sec:supp-place}).

\section{Conclusion}
\label{sec:conclusion}

We have shown that question-aware visual token compression benefits from separating frame-level relevance scoring from token-level selection. Building on this finding, FraCT achieves state-of-the-art accuracy among training-free pre-LLM compressors across token budgets from 10\% down to 1\%, with computational costs comparable to question-agnostic methods.

\noindent\textbf{Limitations.}
FraCT requires recompressing a video for each question, unlike question-agnostic methods that can reuse the same compressed tokens. It also relies on a contrastively trained vision encoder for frame scoring; when the backbone's visual features are no longer aligned with text, as in Qwen3-VL, a separate encoder is needed.

\section*{LLM Usage Statement}
We used Claude (Anthropic) and Codex (OpenAI) to assist with the preparation of this paper. These tools were mainly used for language polishing, grammar correction, improving the writing of related work and formatting of citations, assisting with code development, and refining figures and diagrams. AI-assisted code was reviewed and modified by the authors. We did not use LLMs to develop research ideas, design or conduct experiments, analyze results, or create datasets. All research contributions and conclusions are our own, and we take full responsibility for the content of this paper.

{
    \small
    \bibliographystyle{ieeenat_fullname}
    \bibliography{main}
}
\clearpage
\setcounter{page}{1}
\maketitlesupplementary
\backrefsetup{disable}
\appendix

\section{Experimental Details}
\label{sec:supp-details}

\subsection{Benchmarks}
\label{sec:supp-bench}
We use the multiple-choice questions of four benchmarks.
MVBench~\cite{li2024mvbench} defines 20 tasks of 200 questions each; we use the 19 tasks with publicly distributed videos
(3,800 questions), since fine-grained pose needs videos from NTU RGB+D~\cite{shahroudy2016ntu}.
LongVideoBench~\cite{wu2024longvideobench} is evaluated on its validation set (1,337 questions),
MLVU~\cite{zhou2025mlvu} on its development set (2,174 questions) and Video-MME~\cite{fu2025videomme} on all 2,700
questions without subtitles.
Frame sampling, splits and metrics follow LMMs-Eval~\cite{zhang2024lmmseval}.
MLVU reports M-avg, the mean accuracy over its seven tasks; the other three report accuracy over questions.
Intervals resample videos within each benchmark, independently across benchmarks, and are paired within a table.

\subsection{Reproduction Details of Compared Methods}
\label{sec:supp-repro}
\begin{table}[t]
\centering
\small
\setlength{\tabcolsep}{3pt}
\resizebox{\columnwidth}{!}{\begin{tabular}{lcccc}
\toprule
 & 10\% (627) & 5\% (314) & 2.5\% (157) & 1\% (63) \\
\midrule
Tango~\cite{tango2026} & 647--651 & 334--336 & 176--178 & 79--80 \\
HoliTom (w/o M)~\cite{holitom2025} & 643 & 329--330 & 172--173 & 74--80 \\
UniComp~\cite{unicomp2026} & 497--632 & 280--325 & 156--169 & 68--73 \\
FastVID~\cite{shen2025fastvid} & 639--640 & 319--320 & 159--160 & 64 \\
FlashVID~\cite{flashvid2026}, layer average & 651 & 343--344 & 190--191 & 77 \\
\bottomrule
\end{tabular}}
\caption{Mean tokens per video of the methods that meet the budget approximately on LLaVA-OneVision (range over the four
benchmarks). UniComp includes its newline tokens. The other methods meet the budget exactly.}
\label{tab:supp_counts}
\end{table}

All methods receive the same frames and visual tokens, and the LLM answers the same prompt.
We use official code where it is released, with the settings of its scripts.
On LLaVA-OneVision, only SimpleCluster publishes a setting at 5\% or less, so for the other methods we extend the published
rule to our budgets as follows.
Methods controlled by a retention ratio meet the budget approximately (Tab.~\ref{tab:supp_counts}).
Accuracy rows come from RTX A6000, RTX 6000 Ada and RTX PRO 6000 Blackwell GPUs (Sec.~\ref{sec:supp-gpu}).

\paragraph{Question-agnostic methods.}
SimpleCluster~\cite{simplecluster2026} uses the official core with 10 iterations and one cluster per budgeted token.
Tango~\cite{tango2026} (context share 0.4, 7 neighbours, $\alpha=1.5$, $\beta=0.6$) and HoliTom (w/o M)~\cite{holitom2025}
($\beta=0.6$, $D=0$, $K=7$) use their official code, with the budget share as the retention ratio and the published
similarity threshold 0.65 at every budget.
UniComp~\cite{unicomp2026} uses its official code ($U_f=0.005$, $U_c=0.2$) with the budget as an upper limit.
FLoC~\cite{floc2025} has no released code: we re-implement unweighted facility location over all tokens of the video,
without merging.
FastVID~\cite{shen2025fastvid} is a port of the official code ($c=8$, $\tau=0.9$, $d=0.4$, $p=4$, $\beta=0.6$); we keep 20,
10, 5 and 2 tokens per frame to meet the budget, one more than the official rule, which raises its accuracy by
0.2, 0.5, 2.2 and 1.9 points.
VisionZip~\cite{visionzip2025} uses DyToK's adaptation after pooling, with dominant and contextual tokens in the ratio 6:1.

\paragraph{Methods that use the question.}
MMTok~\cite{mmtok2026}, published on images, uses its official selector ($\alpha=0.5$, $\tau_{tv}=0.02$, $\tau_{vv}=0.2$)
with all tokens of the video as one pool.
EchoPrune~\cite{echoprune2026} uses its official scoring (3$\times$3 window, $\tau=0.1$).
CDPruner~\cite{zhang2025cdpruner} releases CLIP code only: we port its greedy selection with the SigLIP relevance of the
paper and equal per-frame quotas.
EADP~\cite{eadp2026} is our re-implementation of the official LLaVA-Video code on LLaVA-OneVision ($\alpha=0.5$,
$\beta=2.0$, entropy share 0.5); as in that code, its text model reads the lmms-eval prompt of the benchmark.
DyToK~\cite{dytok2025} uses the published 0.5B model, layers 16--23 and the ratio 6:1, with the total set to the budget.
AKS~\cite{tang2025aks} (official selection re-implemented, $t_1=0.8$, $t_2=-100$, BLIP~\cite{li2022blip} scores) and
BOLT~\cite{liu2025bolt} (official sampler, CLIP ViT-L/14-336) choose whole frames among the 32 frames rather than at 1 fps.
FlashVID~\cite{flashvid2026} uses the official code and script values (expansion 1.25, layer 20, keep share 0.3).
FlexSelect~\cite{flexselect2025} uses layer 19 and, as its released code does, the maximum over heads and question tokens,
with all 32 frames as one set.

\paragraph{Other backbones.}
On LLaVA-Video, methods keep the official layout where one is defined, and Tango runs before the LLM only, as in the Tango
row of its own table.
On Qwen3-VL, only FlashVID publishes a setting (32 frames, 10\% or more), and we use its script values;
SimpleCluster uses its core functions and FastVID its Qwen2.5-VL code, with DeepStack features following the selection.
Tango is adapted from its Qwen2.5-VL code, and HoliTom and UniComp from their LLaVA code, to Qwen3-VL's pairs of frames.
At 1\%, Tango (on LLaVA-Video) and FlashVID keep about 1.4 to 1.9 times the budget.

\subsection{Computational Cost Estimation}
\label{sec:supp-cost}
FLOPs are measured per question over five videos, counting matrix products and attention but not element-wise
operations such as distance computations, as the sum of the vision encoder, relevance scoring, token selection and
merging, and the LLM prefill.
Extra weights are the parameters of the models a method needs besides the backbone.
Latency is the sum of the per-step medians over 120 Video-MME videos on one RTX A6000, with one question per video, in a
run without the counter.
AKS and BOLT encode only the frames they keep, so their vision-encoder cost falls with the budget.

\subsection{Scoring Frames on Qwen3-VL}
\label{sec:supp-q3}
\begin{table}[t]
\centering
\small
\setlength{\tabcolsep}{3pt}
\resizebox{\columnwidth}{!}{\begin{tabular}{lccc}
\toprule
 & \multicolumn{2}{c}{Planted sign} & Evidence \\
\cmidrule(lr){2-3}
Frames scored with & AUROC & First (\%) & AUROC \\
\midrule
SigLIP2~\cite{tschannen2025siglip2} head on the backbone's features & 0.78 [0.75, 0.82] & 10 & 0.65 [0.64, 0.67] \\
LLM input embeddings & 0.53 [0.49, 0.57] & 2 & 0.56 [0.55, 0.58] \\
Separate SigLIP (FraCT) & 0.93 [0.91, 0.95] & 64 & 0.70 [0.68, 0.71] \\
\bottomrule
\end{tabular}}
\caption{Scoring frames on Qwen3-VL-8B. Planted sign: the frame pair with the sign; First: share of videos in which it ranks first. Evidence: the frame pairs annotated as evidence.
95\% intervals in brackets.}
\label{tab:supp_q3diag}
\end{table}

Because the vision towers of both LLaVA backbones keep SigLIP's weights nearly unchanged, FraCT can obtain frame
embeddings on them by applying SigLIP's pooling head to the backbone's own vision features (\cref{sec:read}).
Block by block, the mean cosine between the weight matrices of their attention and MLP layers and those of
SigLIP-so400m-patch14-384 is 0.9998 or above.
Qwen3-VL's vision encoder also starts from a SigLIP model, SigLIP2-so400m-patch16-384~\cite{tschannen2025siglip2}, but
its weights change substantially in training: the same cosine to SigLIP2 falls from 0.98 at the first block to 0.90 at
the middle block and 0.53 at the last.
SigLIP2's pooling head, which Qwen3-VL does not keep, may therefore no longer turn the encoder's features into reliable
frame embeddings.

To test this, \cref{tab:supp_q3diag} compares three ways of scoring frames on Qwen3-VL, each computing the relevance of
\cref{eq:relevance} for every pair of frames that Qwen3-VL encodes together:
(i)~SigLIP2's head on the backbone's features, \ie, the final layer normalization and pooling head of the original
SigLIP2 checkpoint applied to the output of Qwen3-VL's own encoder, with SigLIP2's text encoder, as FraCT does with
SigLIP on the LLaVA backbones;
(ii)~the LLM input embeddings, \ie, the cosine between the mean of the pair's tokens at the LLM input and the mean input
embedding of the text;
and (iii)~a separate SigLIP that embeds the frames itself, at the cost of a second image encoder.
We evaluate them in two settings.
In the planted-sign setting (\cref{sec:revisit-mis}), the sign is pasted onto one input frame of each of 214 Video-MME
videos, and a reliable scorer should rank the pair holding the sign above the other pairs (AUROC) and, ideally, first.
On the 816 Video-MME questions whose KFS-Bench annotations~[\hyperlink{suppref-kfs}{S1}] mark both evidence and other
pairs among the input frames, a reliable scorer should separate the evidence pairs from the others.

The results confirm that the head no longer works well on Qwen3-VL.
With (i), the pair holding the sign reaches an AUROC of 0.78, against 0.96 for the same procedure on LLaVA-OneVision
(\cref{tab:vidstg}), and ranks first in only 10\% of the videos; (ii) is close to chance in both settings.
Only the separate SigLIP (iii) scores frames reliably, with AUROCs of 0.93 on the sign and 0.70 on the evidence pairs,
against 0.78 and 0.65 for (i).
Therefore, on Qwen3-VL, FraCT scores frames with a separate SigLIP: SigLIP-so400m-patch14-384, the checkpoint both
LLaVA vision towers start from, embeds every input frame, and each pair takes the mean relevance of its two frames.

\subsection{Implementation of FraCT}
\label{sec:supp-impl}
In this section, we provide implementation details of FraCT that are not covered in \cref{sec:method}.

\paragraph{Relevance scoring.}
On the LLaVA backbones, FraCT applies SigLIP's pooling head to the vision features that the backbone feeds into its
projector (\cref{sec:read}).
The texts it compares with these frame embeddings each concatenate the question with one answer option, without the
option letter (\cref{eq:relevance}).
Since SigLIP's text encoder accepts at most 64 tokens, longer texts are truncated, which affects at least one option in
44\% of LongVideoBench questions and in at most 4\% of the questions in the other benchmarks.

\paragraph{Token selection.}
Greedy selection keeps its $1 - 1/e$ approximation guarantee only if the objective is non-negative, but cosine
similarities can be negative.
FraCT therefore initializes the coverage of every token to $-1$, the minimum cosine value, before the greedy selection
(\cref{sec:spend}).
This adds only a constant $\sum_{i=1}^{N} w_{t(i)}$ to the objective in \cref{eq:fl} and therefore does not change which
tokens are selected.

\section{Additional Results}
\label{sec:supp-results}

\subsection{Full Results on LLaVA-OneVision}
\label{sec:supp-ov}
\begin{table*}[t]
\centering
\scriptsize
\setlength{\tabcolsep}{1.6pt}
\resizebox{\textwidth}{!}{\begin{tabular}{lcccccccccccccccccccc}
\toprule
 & \multicolumn{5}{c}{10\% (627 tokens)} & \multicolumn{5}{c}{5\% (314 tokens)} & \multicolumn{5}{c}{2.5\% (157 tokens)} & \multicolumn{5}{c}{1\% (63 tokens)} \\
\cmidrule(lr){2-6}\cmidrule(lr){7-11}\cmidrule(lr){12-16}\cmidrule(lr){17-21}
Method & MVB & LVB & MLVU & VMME & Avg. & MVB & LVB & MLVU & VMME & Avg. & MVB & LVB & MLVU & VMME & Avg. & MVB & LVB & MLVU & VMME & Avg. \\
\midrule
Uncompressed (6,272 tokens) & 58.7 & 56.1 & 63.2 & 59.0 & 59.2 & 58.7 & 56.1 & 63.2 & 59.0 & 59.2 & 58.7 & 56.1 & 63.2 & 59.0 & 59.2 & 58.7 & 56.1 & 63.2 & 59.0 & 59.2 \\
\midrule \rowcolor{gray!15}\multicolumn{21}{l}{\emph{Question-agnostic}} \\
\hspace{4mm}SimpleCluster~\cite{simplecluster2026} & 56.5 & 55.1 & 62.2 & 56.6 & 57.6 & 55.4 & 53.8 & 61.1 & 55.5 & 56.5 & 54.1 & 50.2 & 58.7 & 54.4 & 54.3 & 51.3 & 48.6 & 57.1 & 51.3 & 52.1 \\
\hspace{4mm}Tango~\cite{tango2026} & 57.3 & 56.1 & 62.7 & 57.3 & 58.3 & \textbf{56.5} & 53.6 & 61.3 & 55.4 & 56.7 & 54.2 & 49.7 & 58.3 & 53.4 & 53.9 & 52.1 & 48.5 & 55.4 & 51.0 & 51.7 \\
\hspace{4mm}HoliTom (w/o M)~\cite{holitom2025} & \textbf{57.5} & 55.3 & 61.3 & 57.0 & 57.8 & 55.6 & 52.1 & 59.5 & 54.8 & 55.5 & 53.5 & 49.3 & 58.0 & 51.7 & 53.1 & 50.5 & 46.7 & 55.4 & 48.6 & 50.3 \\
\hspace{4mm}UniComp~\cite{unicomp2026} & 56.0 & 55.6 & 62.0 & 56.7 & 57.6 & 55.5 & 52.9 & 60.2 & 55.0 & 55.9 & 52.8 & 51.2 & 57.6 & 50.3 & 53.0 & 48.7 & 46.7 & 53.3 & 46.6 & 48.8 \\
\hspace{4mm}FLoC~\cite{floc2025}$^\dagger$ & 57.0 & 54.6 & 62.7 & 57.3 & 57.9 & 55.8 & 52.3 & 60.5 & 56.1 & 56.2 & 53.6 & 50.5 & 58.5 & 53.3 & 54.0 & 50.1 & 47.9 & 54.9 & 50.5 & 50.8 \\
\hspace{4mm}FastVID~\cite{shen2025fastvid} & 56.6 & 54.7 & 60.5 & 56.8 & 57.2 & 54.6 & 52.7 & 58.6 & 54.9 & 55.2 & 51.7 & 49.6 & 56.3 & 50.5 & 52.0 & 44.4 & 43.2 & 51.6 & 46.2 & 46.4 \\
\hspace{4mm}VisionZip~\cite{visionzip2025} & 53.4 & 49.4 & 60.4 & 53.2 & 54.1 & 46.8 & 44.6 & 56.2 & 48.2 & 49.0 & 42.4 & 43.8 & 54.3 & 46.4 & 46.7 & 41.5 & 43.0 & 52.7 & 44.1 & 45.3 \\
\midrule \rowcolor{gray!15}\multicolumn{21}{l}{\emph{Score tokens before the LLM, select tokens}} \\
\hspace{4mm}MMTok~\cite{mmtok2026}$^\S$ & 56.8 & 54.1 & 61.2 & 56.4 & 57.1 & 54.9 & 52.3 & 60.1 & 55.1 & 55.6 & 53.5 & 49.8 & 58.3 & 53.7 & 53.8 & 50.0 & 47.2 & 54.7 & 50.0 & 50.5 \\
\hspace{4mm}EchoPrune~\cite{echoprune2026} & 55.1 & 52.2 & 60.6 & 54.7 & 55.7 & 53.4 & 47.3 & 58.7 & 50.4 & 52.4 & 50.4 & 45.5 & 54.8 & 49.7 & 50.1 & 46.0 & 44.7 & 52.3 & 45.7 & 47.2 \\
\midrule \rowcolor{gray!15}\multicolumn{21}{l}{\emph{Score tokens before the LLM, select per frame}} \\
\hspace{4mm}CDPruner~\cite{zhang2025cdpruner} & 53.1 & 52.5 & 60.4 & 54.1 & 55.0 & 50.7 & 48.5 & 56.6 & 51.7 & 51.9 & 47.8 & 46.7 & 55.8 & 50.8 & 50.3 & 44.9 & 45.0 & 54.0 & 48.4 & 48.1 \\
\hspace{4mm}EADP~\cite{eadp2026} & 55.4 & 54.7 & 60.1 & 56.2 & 56.6 & 53.2 & 51.9 & 58.6 & 53.8 & 54.4 & 51.0 & 47.6 & 56.1 & 50.8 & 51.4 & 46.4 & 45.5 & 53.2 & 46.6 & 47.9 \\
\midrule \rowcolor{gray!15}\multicolumn{21}{l}{\emph{Score frames before the LLM, select per frame}} \\
\hspace{4mm}DyToK~\cite{dytok2025} & 54.8 & 50.6 & 59.9 & 55.5 & 55.2 & 49.8 & 45.6 & 57.3 & 50.5 & 50.8 & 45.2 & 44.5 & 54.6 & 48.3 & 48.1 & 41.6 & 43.1 & 52.3 & 45.3 & 45.6 \\
\hspace{4mm}AKS~\cite{tang2025aks}$^\flat$ & \textit{55.0} & \textit{53.9} & \textit{61.2} & \textit{54.7} & \textit{56.2} & \textit{52.7} & \textit{51.7} & \textit{58.6} & \textit{51.6} & \textit{53.6} & \textit{50.1} & \textit{50.6} & \textit{56.0} & \textit{48.8} & \textit{51.4} & \textit{50.1} & \textit{50.6} & \textit{56.0} & \textit{48.8} & \textit{51.4} \\
\hspace{4mm}BOLT~\cite{liu2025bolt}$^\flat$ & \textit{53.4} & \textit{53.5} & \textit{59.9} & \textit{52.8} & \textit{54.9} & \textit{50.0} & \textit{48.5} & \textit{54.5} & \textit{46.4} & \textit{49.8} & \textit{49.1} & \textit{44.1} & \textit{50.4} & \textit{43.4} & \textit{46.7} & \textit{49.1} & \textit{44.1} & \textit{50.4} & \textit{43.4} & \textit{46.7} \\
\midrule \rowcolor{gray!15}\multicolumn{21}{l}{\emph{Score tokens inside the LLM}} \\
\hspace{4mm}FlashVID~\cite{flashvid2026} & 56.6 & 55.1 & 63.4 & 58.0 & 58.3 & 55.0 & 53.3 & 60.2 & 54.4 & 55.7 & 52.2 & 49.4 & 57.4 & 51.7 & 52.7 & 43.6 & 44.4 & 52.7 & 46.9 & 46.9 \\
\midrule \rowcolor{gray!15}\multicolumn{21}{l}{\emph{Higher cost: score all tokens at layer 19 of the LLM}} \\
\rowcolor{gray!15}\hspace{4mm}\color{gray}FlexSelect~\cite{flexselect2025} & \color{gray}57.7 & \color{gray}57.2 & \color{gray}64.9 & \color{gray}60.2 & \color{gray}60.0 & \color{gray}56.3 & \color{gray}57.8 & \color{gray}64.2 & \color{gray}58.9 & \color{gray}59.3 & \color{gray}55.3 & \color{gray}55.1 & \color{gray}63.7 & \color{gray}57.3 & \color{gray}57.8 & \color{gray}53.6 & \color{gray}52.8 & \color{gray}61.8 & \color{gray}55.4 & \color{gray}55.9 \\
\midrule \rowcolor{gray!15}\multicolumn{21}{l}{\emph{Score frames before the LLM, select tokens}} \\
\hspace{4mm}\textbf{FraCT (ours)} & 56.8 & \textbf{58.6} & \textbf{64.4} & \textbf{58.1} & \textbf{59.5} & 55.4 & \textbf{57.3} & \textbf{63.6} & \textbf{56.6} & \textbf{58.2} & \textbf{54.3} & \textbf{55.3} & \textbf{62.1} & \textbf{55.0} & \textbf{56.7} & \textbf{52.4} & \textbf{51.5} & \textbf{59.1} & \textbf{53.3} & \textbf{54.1} \\
\bottomrule
\end{tabular}}
\caption{Comparison with state-of-the-art methods on LLaVA-OneVision-7B on every benchmark at 10, 5, 2.5 and 1\% of the input (Tab.~\ref{tab:main}). Bold, italics and marks as in Tab.~\ref{tab:main}.}
\label{tab:supp_ov_all}
\end{table*}

\Cref{tab:supp_ov_all} reports \cref{tab:main} on every benchmark at every budget, including the results at 5 and 2.5\%
that \cref{tab:main} gives only as averages.
Excluding FlexSelect, FraCT is the most accurate on LongVideoBench, MLVU and Video-MME at every budget; its lead over the
best compared method is largest on LongVideoBench, up to 4.1 points at 2.5\%.
On MVBench, it is the most accurate at 2.5 and 1\%, and 0.7 and 1.1 points below the best compared method at 10 and 5\%
(HoliTom (w/o M) and Tango, respectively).

\subsection{Full Results on LLaVA-Video and Qwen3-VL}
\label{sec:supp-backbones}
\begin{table*}[t]
\centering
\scriptsize
\setlength{\tabcolsep}{1.6pt}
\resizebox{\textwidth}{!}{\begin{tabular}{lcccccccccccccccccccc}
\toprule
 & \multicolumn{5}{c}{10\%} & \multicolumn{5}{c}{5\%} & \multicolumn{5}{c}{2.5\%} & \multicolumn{5}{c}{1\%} \\
\cmidrule(lr){2-6}\cmidrule(lr){7-11}\cmidrule(lr){12-16}\cmidrule(lr){17-21}
Method & MVB & LVB & MLVU & VMME & Avg. & MVB & LVB & MLVU & VMME & Avg. & MVB & LVB & MLVU & VMME & Avg. & MVB & LVB & MLVU & VMME & Avg. \\
\midrule
\rowcolor{gray!15}\multicolumn{21}{l}{\emph{LLaVA-Video-7B}} \\
Uncompressed (10,816 tokens) & 62.2 & 61.6 & 69.7 & 64.1 & 64.4 & 62.2 & 61.6 & 69.7 & 64.1 & 64.4 & 62.2 & 61.6 & 69.7 & 64.1 & 64.4 & 62.2 & 61.6 & 69.7 & 64.1 & 64.4 \\
SimpleCluster~\cite{simplecluster2026} & 59.3 & 58.5 & 65.0 & 60.6 & 60.8 & 57.4 & 56.4 & 63.3 & 58.4 & 58.9 & 56.1 & 54.2 & 60.9 & 56.8 & 57.0 & 53.7 & 52.0 & 58.0 & 54.8 & 54.6 \\
Tango~\cite{tango2026} & 58.9 & 57.7 & 65.0 & \textbf{61.7} & 60.8 & 57.3 & 56.4 & 63.1 & 59.8 & 59.2 & \textbf{56.6} & 54.6 & 59.9 & 57.6 & 57.2 & \textbf{55.4} & 52.0 & 56.9 & 54.8 & 54.8 \\
HoliTom (w/o M)~\cite{holitom2025} & 59.3 & 57.2 & 65.7 & 61.5 & 60.9 & \textbf{58.4} & 55.2 & 61.7 & 59.9 & 58.8 & 55.9 & 52.8 & 58.3 & 56.2 & 55.8 & 51.1 & 50.6 & 55.8 & 51.9 & 52.4 \\
UniComp~\cite{unicomp2026} & 56.2 & 58.0 & 65.0 & 59.1 & 59.6 & 55.6 & 56.4 & 62.0 & 56.7 & 57.7 & 53.3 & 52.1 & 58.8 & 53.1 & 54.3 & 50.8 & 49.3 & 52.7 & 48.0 & 50.2 \\
FastVID~\cite{shen2025fastvid} & \textbf{60.6} & 58.1 & 64.8 & 61.4 & 61.2 & 58.3 & 55.6 & 60.7 & 57.6 & 58.0 & 55.6 & 51.8 & 56.0 & 55.2 & 54.6 & 50.7 & 48.8 & 53.2 & 51.8 & 51.1 \\
FlashVID~\cite{flashvid2026} & 59.9 & 58.6 & 65.8 & 60.6 & 61.2 & 56.9 & 55.6 & 61.7 & 57.9 & 58.1 & 55.1 & 52.9 & 58.1 & 54.1 & 55.0 & 46.1 & 46.9 & 53.8 & 47.9 & 48.7 \\
\textbf{FraCT (ours)} & 59.0 & \textbf{60.2} & \textbf{68.9} & 61.6 & \textbf{62.4} & 57.7 & \textbf{57.8} & \textbf{67.2} & \textbf{60.2} & \textbf{60.7} & 56.1 & \textbf{59.2} & \textbf{65.7} & \textbf{58.3} & \textbf{59.8} & 54.4 & \textbf{55.0} & \textbf{61.3} & \textbf{56.2} & \textbf{56.7} \\
\midrule \rowcolor{gray!15}\multicolumn{21}{l}{\emph{Qwen3-VL-8B}} \\
Uncompressed (up to 16,384 tokens) & 68.5 & 63.5 & 72.6 & 69.1 & 68.4 & 68.5 & 63.5 & 72.6 & 69.1 & 68.4 & 68.5 & 63.5 & 72.6 & 69.1 & 68.4 & 68.5 & 63.5 & 72.6 & 69.1 & 68.4 \\
SimpleCluster~\cite{simplecluster2026} & 65.3 & 60.6 & 67.2 & 65.3 & 64.6 & \textbf{64.7} & 59.8 & 65.9 & 63.6 & 63.5 & \textbf{63.8} & 57.1 & 62.5 & 61.2 & 61.2 & \textbf{60.6} & 54.6 & 58.8 & 57.7 & 57.9 \\
Tango~\cite{tango2026} & 65.6 & 60.4 & 66.5 & 63.5 & 64.0 & 63.6 & 57.0 & 63.4 & 60.8 & 61.2 & 60.9 & 54.6 & 60.7 & 56.9 & 58.3 & 56.8 & 52.7 & 57.5 & 54.7 & 55.4 \\
HoliTom (w/o M)~\cite{holitom2025} & \textbf{66.2} & 60.0 & 65.7 & 64.4 & 64.1 & 64.3 & 55.8 & 61.4 & 59.1 & 60.2 & 60.6 & 53.7 & 57.1 & 56.3 & 56.9 & 52.9 & 49.2 & 54.5 & 51.4 & 52.0 \\
UniComp~\cite{unicomp2026} & 63.4 & 60.2 & 67.0 & 62.4 & 63.2 & 61.1 & 54.4 & 63.4 & 58.6 & 59.4 & 57.3 & 50.2 & 56.9 & 54.1 & 54.6 & 48.4 & 45.8 & 49.8 & 46.6 & 47.7 \\
FastVID~\cite{shen2025fastvid} & 63.6 & 59.1 & 65.9 & 61.9 & 62.6 & 62.9 & 56.5 & 62.0 & 58.7 & 60.0 & 60.9 & 54.5 & 58.3 & 55.0 & 57.2 & 55.9 & 51.5 & 55.1 & 51.9 & 53.6 \\
FlashVID~\cite{flashvid2026} & 65.5 & 59.6 & 66.7 & 64.1 & 64.0 & 63.2 & 56.7 & 62.0 & 60.1 & 60.5 & 58.6 & 53.3 & 59.1 & 55.6 & 56.6 & 53.3 & 51.5 & 54.9 & 51.8 & 52.9 \\
\textbf{FraCT (ours)}$^\ddagger$ & 65.4 & \textbf{61.9} & \textbf{69.9} & \textbf{66.6} & \textbf{65.9} & 63.9 & \textbf{61.3} & \textbf{68.8} & \textbf{64.4} & \textbf{64.6} & 61.6 & \textbf{59.9} & \textbf{67.6} & \textbf{62.4} & \textbf{62.9} & 59.1 & \textbf{57.7} & \textbf{63.9} & \textbf{59.7} & \textbf{60.1} \\
\bottomrule
\end{tabular}}
\caption{Comparison with state-of-the-art methods on LLaVA-Video-7B and Qwen3-VL-8B at 10, 5, 2.5 and 1\% of the input (Fig.~\ref{fig:budget}). Bold: best per backbone. $^\ddagger$Frames scored with a separate SigLIP.}
\label{tab:supp_backbones}
\end{table*}

\Cref{tab:supp_backbones} reports the comparison of \cref{fig:budget} on every benchmark at every budget, together with
UniComp~\cite{unicomp2026}.
On LLaVA-Video, FraCT is the most accurate on LongVideoBench and MLVU at every budget, and on Video-MME at every budget
except 10\%, where it is 0.1 points below Tango.
On Qwen3-VL, it is the most accurate on LongVideoBench, MLVU and Video-MME at every budget.
On both backbones, its lead is largest on MLVU, up to 4.8 points on LLaVA-Video and 5.1 points on Qwen3-VL.
On MVBench, it is below the best compared method at every budget on both backbones, by 0.5 to 1.6 points on LLaVA-Video
and by 0.8 to 2.2 points on Qwen3-VL.

\subsection{Frame Relevance in Other Compressors}
\label{sec:supp-plugin}
\begin{table}[t]
\centering
\small
\setlength{\tabcolsep}{3pt}
\begin{tabular}{lcccc}
\toprule
 & 10\% & 5\% & 2.5\% & 1\% \\
\midrule
\rowcolor{gray!15}\multicolumn{5}{l}{\emph{SimpleCluster~\cite{simplecluster2026}}} \\
\quad without the question & 58.2 & 56.5 & 54.3 & 51.8 \\
\quad + FraCT's frame weights & +0.3 & +0.8$^\ast$ & +1.0$^\ast$ & +1.9$^\ast$ \\
\rowcolor{gray!15}\multicolumn{5}{l}{\emph{KiToke-style KDE~\cite{kitoke2026} (our re-implementation)}} \\
\quad without the question & 57.2 & 55.5 & 53.6 & 50.8 \\
\quad + FraCT's frame weights & +0.7$^\ast$ & +1.3$^\ast$ & +1.7$^\ast$ & +2.0$^\ast$ \\
\rowcolor{gray!15}\multicolumn{5}{l}{\emph{Facility location + merging (= FraCT)}} \\
\quad without the question & 58.2 & 56.7 & 55.1 & 52.2 \\
\quad + FraCT's frame weights & +1.3$^\ast$ & +1.6$^\ast$ & +1.6$^\ast$ & +1.9$^\ast$ \\
\bottomrule
\end{tabular}
\caption{FraCT's frame relevance as weights in question-agnostic compressors that select tokens, on
LLaVA-OneVision. First row of each pair: accuracy without the question; second row: change with the weights.
$^\ast$Significant at the 95\% level.}
\label{tab:plugin}
\end{table}

To examine whether FraCT's frame relevance benefits other token selection methods, we add its frame weights
(\cref{eq:weight}) to two question-agnostic compressors that select tokens from the whole video, leaving all other
components unchanged (\cref{tab:plugin}).
In SimpleCluster~\cite{simplecluster2026}, the weights are applied in both the centroid update of the clustering and the
averaging that forms each output token.
In a KiToke-style density sampler~\cite{kitoke2026}, which we re-implement without its interval merging, each token is
sampled with probability proportional to its frame weight divided by its density.
For reference, the last pair of rows applies the same weights to facility location with merging, which yields FraCT
(\cref{tab:ablation}).
The frame weights improve accuracy at every budget, with larger gains at lower budgets: up to 1.9 points for
SimpleCluster and 2.0 points for the density sampler, and all gains are significant except for SimpleCluster at 10\%.
These results show that the frame weights also help compressors other than facility location.
Note that SimpleCluster without the question differs slightly from its row in \cref{tab:main} because the two come from
separate runs.

\subsection{Whole Frames on a Second GPU}
\label{sec:supp-gpu}
\begin{table}[t]
\centering
\small
\setlength{\tabcolsep}{3.5pt}
\begin{tabular}{lccc}
\toprule
Selected tokens (frames' worth) & 196 (1) & 392 (2) & 784 (4) \\
\midrule
(a) whole frames & 53.1 & 54.4 & 56.0 \\
(b) whole frames + merging & 54.7 & 56.0 & 57.1 \\
(c) token pool & 56.5 & 58.4 & 59.0 \\
(d) \textbf{token pool + merging (FraCT)} & 57.1 & 58.4 & 59.3 \\
\midrule
(c) $-$ (a) & +3.4 & +4.0 & +3.0 \\
(d) $-$ (b) & +2.4 & +2.4 & +2.2 \\
\bottomrule
\end{tabular}
\caption{Table~\ref{tab:wholeframe} repeated on an RTX PRO 6000 Blackwell GPU (Tab.~\ref{tab:wholeframe}: RTX A6000).}
\label{tab:supp_wholeframe_blackwell}
\end{table}

Since our experiments were run on three GPU types (Sec.~\ref{sec:supp-repro}), we examine how much the hardware affects
the results.
\Cref{tab:supp_wholeframe_blackwell} repeats the whole-frame experiment of \cref{tab:wholeframe}, run on an RTX A6000,
on an RTX PRO 6000 Blackwell GPU with the same videos, questions, and budgets.
Individual results differ by at most 0.4 points between the two GPUs, and the conclusions remain unchanged: selecting
tokens globally improves accuracy by 3.0--4.0 points over retaining whole frames, and by 2.2--2.4 points when unselected
tokens are merged in both cases.

\subsection{Placement of Merged Tokens}
\label{sec:supp-place}
\begin{table}[t]
\centering
\small
\setlength{\tabcolsep}{3pt}
\begin{tabular}{lcccc}
\toprule
 & 10\% & 5\% & 2.5\% & 1\% \\
\midrule
\rowcolor{gray!15}\multicolumn{5}{l}{\emph{LLaVA-OneVision}} \\
MVBench (19 tasks) & +1.0$^\ast$ & +0.5 & +0.5 & +0.8 \\
\quad 5 CLEVRER tasks & +3.6$^\ast$ & +3.3$^\ast$ & +1.8 & +2.9$^\ast$ \\
\quad other 14 tasks & +0.1 & $-$0.5 & 0.0 & 0.0 \\
LongVideoBench & +0.2 & $-$0.2 & $-$0.5 & $-$0.7 \\
MLVU & $-$0.2 & +1.0$^\ast$ & +0.6 & $-$0.5 \\
Video-MME & 0.0 & +0.5 & $-$0.1 & +0.7 \\
\rowcolor{gray!15}\multicolumn{5}{l}{\emph{LLaVA-Video}} \\
MVBench (19 tasks) & +0.9$^\ast$ & +0.5 & +0.6 & +0.4 \\
\quad 5 CLEVRER tasks & +2.8$^\ast$ & +3.2$^\ast$ & +2.5$^\ast$ & +1.7 \\
\quad other 14 tasks & +0.2 & $-$0.4 & $-$0.1 & 0.0 \\
LongVideoBench & +0.1 & $-$0.7 & +0.7 & $-$0.6 \\
MLVU & $-$0.2 & $-$0.2 & $-$0.4 & +0.2 \\
Video-MME & $-$0.1 & +0.1 & 0.0 & $-$0.2 \\
\rowcolor{gray!15}\multicolumn{5}{l}{\emph{Qwen3-VL}} \\
MVBench (19 tasks) & +2.7$^\ast$ & +2.6$^\ast$ & +1.8$^\ast$ & +2.6$^\ast$ \\
\quad 5 CLEVRER tasks & +8.0$^\ast$ & +7.7$^\ast$ & +7.0$^\ast$ & +10.7$^\ast$ \\
\quad other 14 tasks & +0.8$^\ast$ & +0.8 & $-$0.1 & $-$0.3 \\
LongVideoBench & $-$0.7 & $-$0.9 & +0.1 & +0.7 \\
MLVU & 0.0 & +0.2 & $-$0.1 & $-$0.1 \\
Video-MME & +0.9$^\ast$ & +1.0$^\ast$ & +0.2 & +0.8 \\
\bottomrule
\end{tabular}
\caption{Placing each merged token where its content starts (FraCT) instead of at its selected token: change in
accuracy, in points. CLEVRER tasks: object existence, moving direction, moving count, moving attribute and
counterfactual inference. $^\ast$Significant at the 95\% level.}
\label{tab:supp_place}
\end{table}

Since a merged token may represent content that persists across several frames, FraCT places it at the frame where this
content first appears rather than at the position of its selected token (\cref{sec:merge}).
\Cref{tab:supp_place} reports the effect of this placement on each benchmark, compared with keeping merged tokens at
their selected tokens (``at the selected token'' in \cref{tab:ablation}).
On LLaVA-OneVision, placing merged tokens at the onset changes the four-benchmark average by at most 0.4 points but
improves MVBench by 0.5--1.0 points.
The improvement comes mainly from the five MVBench tasks built on CLEVRER~[\hyperlink{suppref-clevrer}{S2}], which ask
about moving objects, with gains of up to 3.6 points on LLaVA-OneVision, 3.2 points on LLaVA-Video, and 10.7 points on
Qwen3-VL, whose rotary positions and timestamps encode the time of every token.
On the remaining 14 MVBench tasks and the other three benchmarks, the change ranges from $-$0.9 to $+$1.0 points.
These results suggest that the onset placement mainly benefits questions that depend on object motion.

\subsection{A CLIP Backbone}
\label{sec:supp-clip}
\begin{table*}[t]
\centering
\scriptsize
\setlength{\tabcolsep}{1.6pt}
\resizebox{\textwidth}{!}{\begin{tabular}{lcccccccccccccccccccc}
\toprule
 & \multicolumn{5}{c}{10\%} & \multicolumn{5}{c}{5\%} & \multicolumn{5}{c}{2.5\%} & \multicolumn{5}{c}{1\%} \\
\cmidrule(lr){2-6}\cmidrule(lr){7-11}\cmidrule(lr){12-16}\cmidrule(lr){17-21}
Method & MVB & LVB & MLVU & VMME & Avg. & MVB & LVB & MLVU & VMME & Avg. & MVB & LVB & MLVU & VMME & Avg. & MVB & LVB & MLVU & VMME & Avg. \\
\midrule
Uncompressed (4,608 tokens) & 45.2 & 40.2 & 48.1 & 43.3 & 44.2 & 45.2 & 40.2 & 48.1 & 43.3 & 44.2 & 45.2 & 40.2 & 48.1 & 43.3 & 44.2 & 45.2 & 40.2 & 48.1 & 43.3 & 44.2 \\
\midrule
SimpleCluster~\cite{simplecluster2026} & 45.4 & \textbf{41.1} & 49.9 & 41.2 & 44.4 & 44.3 & 40.5 & 48.8 & 40.6 & 43.5 & 43.6 & 39.3 & 45.6 & 38.9 & 41.9 & 42.6 & 37.2 & 44.4 & 37.4 & 40.4 \\
FLoC~\cite{floc2025}$^\dagger$ & 45.1 & 40.4 & 50.2 & 40.8 & 44.1 & 44.3 & 40.2 & 48.3 & 40.1 & 43.2 & 43.6 & 39.0 & 46.7 & 38.2 & 41.9 & 41.8 & 36.6 & 44.3 & 35.5 & 39.5 \\
FraCT without the question & 45.1 & 41.0 & 50.1 & 41.6 & 44.4 & 44.7 & 40.0 & 48.3 & 40.6 & 43.4 & 43.4 & \textbf{40.1} & 46.2 & 38.4 & 42.0 & 42.5 & 37.1 & 44.3 & 36.9 & 40.2 \\
\textbf{FraCT (ours)} & \textbf{46.4} & 40.1 & \textbf{50.7} & \textbf{42.2} & \textbf{44.8} & \textbf{46.0} & \textbf{41.1} & \textbf{50.0} & \textbf{42.0} & \textbf{44.8} & \textbf{44.3} & 39.5 & \textbf{48.9} & \textbf{40.8} & \textbf{43.4} & \textbf{43.2} & \textbf{37.6} & \textbf{45.9} & \textbf{38.2} & \textbf{41.2} \\
\midrule
Change from using the question & +1.3$^\ast$ & $-$0.9 & +0.6 & +0.6 & +0.4 & +1.3$^\ast$ & +1.0 & +1.7$^\ast$ & +1.5$^\ast$ & +1.4$^\ast$ & +0.9$^\ast$ & $-$0.6 & +2.7$^\ast$ & +2.4$^\ast$ & +1.3$^\ast$ & +0.7$^\ast$ & +0.5 & +1.6$^\ast$ & +1.4$^\ast$ & +1.0$^\ast$ \\
\bottomrule
\end{tabular}}
\caption{FraCT on LLaVA-NeXT-Video-7B, whose vision encoder is CLIP, at 10, 5, 2.5 and 1\% of the input: each frame is scored with the backbone's own CLIP image embedding. Last row: FraCT minus FraCT without the question. $^\ast$Significant at the 95\% level. $^\dagger$Re-implemented from the paper.}
\label{tab:supp_nv}
\end{table*}

To examine whether frame-level scoring depends on SigLIP, we apply FraCT to LLaVA-NeXT-Video-7B~\cite{llavanextvideo2024},
which uses CLIP ViT-L/14-336~\cite{radford2021clip} as its vision encoder without modification and represents 32 frames
with 4,608 visual tokens.
FraCT obtains frame embeddings from the backbone's own CLIP image encoder and text embeddings from CLIP's text encoder,
while token selection and merging remain unchanged.
\Cref{tab:supp_nv} reports the results on each benchmark.
Using the question improves the four-benchmark average by 1.0--1.4 points at 1--5\% budgets and by 0.4 points at 10\%,
where the difference is not significant (\cref{tab:reading}), and FraCT achieves the highest average at every budget.
These results show that frame-level scoring is also effective with a CLIP encoder.

\subsection{Sharpness of the Frame Weights}
\label{sec:supp-beta}
\begin{table}[t]
\centering
\small
\setlength{\tabcolsep}{4pt}
\begin{tabular}{lcccc}
\toprule
Frame weights & 10\% & 5\% & 2.5\% & 1\% \\
\midrule
$w_t^{\beta}$, $\beta = 0.5$ & 59.7 & 58.5 & 56.9 & 53.5 \\
$w_t^{\beta}$, $\beta = 1.5$ & 58.9 & 57.6 & 56.2 & 53.8 \\
$w_t^{\beta}$, $\beta = 2$ & 57.9 & 57.3 & 56.0 & 54.1 \\
\midrule
\textbf{$w_t$ (FraCT, $\beta = 1$)} & 59.5 & 58.2 & 56.7 & 54.1 \\
\bottomrule
\end{tabular}
\caption{Sharpness of the frame weights on LLaVA-OneVision (average of the four benchmarks).}
\label{tab:supp_beta}
\end{table}

We also examine the strength of relevance weighting by replacing $w_t$ in \cref{eq:weight} with
$w_t^{\beta} = \exp\big(\beta (r_t - \mu) / \sigma\big)$ in both token selection and merging, where $\beta = 1$
corresponds to FraCT (\cref{tab:supp_beta}).
Sharper weights ($\beta = 1.5$ or 2) generally reduce accuracy, by up to 0.6 and 1.6 points, most at the higher budgets,
whereas flatter weights ($\beta = 0.5$) perform similarly at 2.5--10\% budgets but fall 0.6 points behind at 1\%.
These results support the default weighting ($\beta = 1$), particularly under tight token budgets.

\paragraph{References of the supplementary material.}
{\small
\noindent[\hypertarget{suppref-kfs}{S1}] Zongyao Li, Kengo Ishida, Satoshi Yamazaki, Xiaotong Ji, and Jianquan Liu.
KFS-Bench: Comprehensive Evaluation of Key Frame Sampling in Long Video Understanding. In WACV, 2026.\par
\noindent[\hypertarget{suppref-clevrer}{S2}] Kexin Yi, Chuang Gan, Yunzhu Li, Pushmeet Kohli, Jiajun Wu, Antonio
Torralba, and Joshua B. Tenenbaum. CLEVRER: Collision Events for Video Representation and Reasoning. In ICLR, 2020.\par
}

\end{document}